\documentclass[letterpaper]{article}
\usepackage[preprint]{aaai2027}
\usepackage[hyphens]{url}
\usepackage{graphicx}
\usepackage{natbib}
\usepackage{caption}
\usepackage{amsmath}
\usepackage{amssymb}
\usepackage{array}
\usepackage{xcolor}
\usepackage{colortbl}
\usepackage{booktabs}
\usepackage{multirow}
\usepackage{tabularx}

\newcolumntype{C}{>{\centering\arraybackslash}X}

\newcommand{\ours}{\textsc{BioScout}}

\title{\textbf{\ours}: Agentic Evidence Navigation for Biomedical\\Knowledge Graph Link Prediction}
\author{
  Pengcheng Wu\textsuperscript{\rm 1},
  Jiahua Rao\textsuperscript{\rm 1}\thanks{Corresponding authors.},
  Yuedong Yang\textsuperscript{\rm 1,2}\footnotemark[1]
}
\affiliations{
  \textsuperscript{\rm 1}School of Computer Science and Engineering, Sun Yat-sen University, Guangzhou, Guangdong, China\\
  \textsuperscript{\rm 2}Guangdong Provincial Key Laboratory of Computational Science, Sun Yat-sen University, Guangzhou, Guangdong, China\\
  wupch7@mail2.sysu.edu.cn, \{raojh7, yangyd25\}@mail.sysu.edu.cn
}

\begin{document}
\pagestyle{plain}\thispagestyle{plain}

\maketitle

\begin{abstract}
Link prediction over biomedical knowledge graphs (KGs) supports drug repurposing, drug--drug interaction prediction, and target discovery. Compared with general KGs, biomedical KGs involve specialized relation semantics, with query-relevant evidence often sparse and distributed across multiple hops. Large language models (LLMs) can leverage biomedical knowledge and entity semantics but cannot process a full KG, requiring a compact, query-specific evidence subgraph. Most methods either fix evidence before prediction, preventing refinement during reasoning, or generate post-hoc explanations that cannot inform prediction. Here, we introduce \textbf{\ours}, an agentic framework that integrates multi-turn evidence acquisition from query-relevant KG regions with relation prediction within a single trajectory. We further design two complementary tools for biomedical KGs that expose relation-diverse connecting paths and type-matched structural analogies. The agent is trained in three stages comprising biomedical knowledge adaptation, KG interaction behavior cloning, and agentic policy optimization. Experiments on three public biomedical benchmarks show that \textbf{\ours} outperforms all baselines, while a single checkpoint consistently outperforms same-scale LLM baselines across heterogeneous relation-prediction tasks on PrimeKG. Ablations and evidence interventions further validate the training pipeline and confirm that predictions depend on query-relevant graph evidence.
\end{abstract}

\section{Introduction}

Identifying previously unrecognized relationships among drugs, diseases, genes, proteins, and pathways is fundamental to biomedical research, enabling drug repurposing, combination therapy development, and therapeutic target identification \citep{pushpakom2019drug,santos2017targets}. The supporting evidence spans drug properties, molecular functions, disease mechanisms, biological pathways, and adverse effects, yet remains distributed across heterogeneous databases and scientific literature \citep{wishart2018drugbank,kanehisa2017kegg}. Biomedical knowledge graphs (KGs) integrate these entities and their typed relations into a unified relational representation. Consequently, formulating biomedical discovery as link prediction over KGs has become a standard paradigm, as it jointly captures graph structure and biomedical semantics \citep{chandak2023building}.

Link prediction over biomedical KGs has traditionally relied on graph neural networks (GNNs), which propagate information along typed relations to score candidate links \citep{schlichtkrull2018rgcn,teru2020grail,zhu2021nbfnet}. Although effective at exploiting graph topology, these models primarily reason over entity identifiers and learned representations. Their predictions are therefore largely constrained by the relations encoded in the KG, with limited capacity to incorporate broader biomedical knowledge, provide directly inspectable evidence, or generalize to query endpoints unseen under task-specific supervision.

Large language models (LLMs) leverage broad biomedical knowledge learned from scientific literature and large-scale biomedical corpora, enabling reasoning over entity semantics \citep{singhal2023clinical}. However, an LLM cannot directly process an entire biomedical KG and must instead operate on a compact, verbalized view of the graph. This constraint is particularly severe for biomedical KGs, which are large and heterogeneous, spanning diverse entity and relation types \citep{chandak2023building}. A poorly selected view may omit critical biological context. The challenge is especially pronounced for sparsely supervised drugs and candidate targets, where direct evidence is limited and prediction depends on heterogeneous multi-hop connections. Moreover, because predicted links may inform downstream therapeutic and clinical research, their supporting graph evidence should be traceable. The central challenge is therefore to determine \emph{which} biomedical evidence to expose to the model and how to acquire it in a verifiable manner.

\begin{figure}[t!]
\centering
\includegraphics[width=0.9\columnwidth]{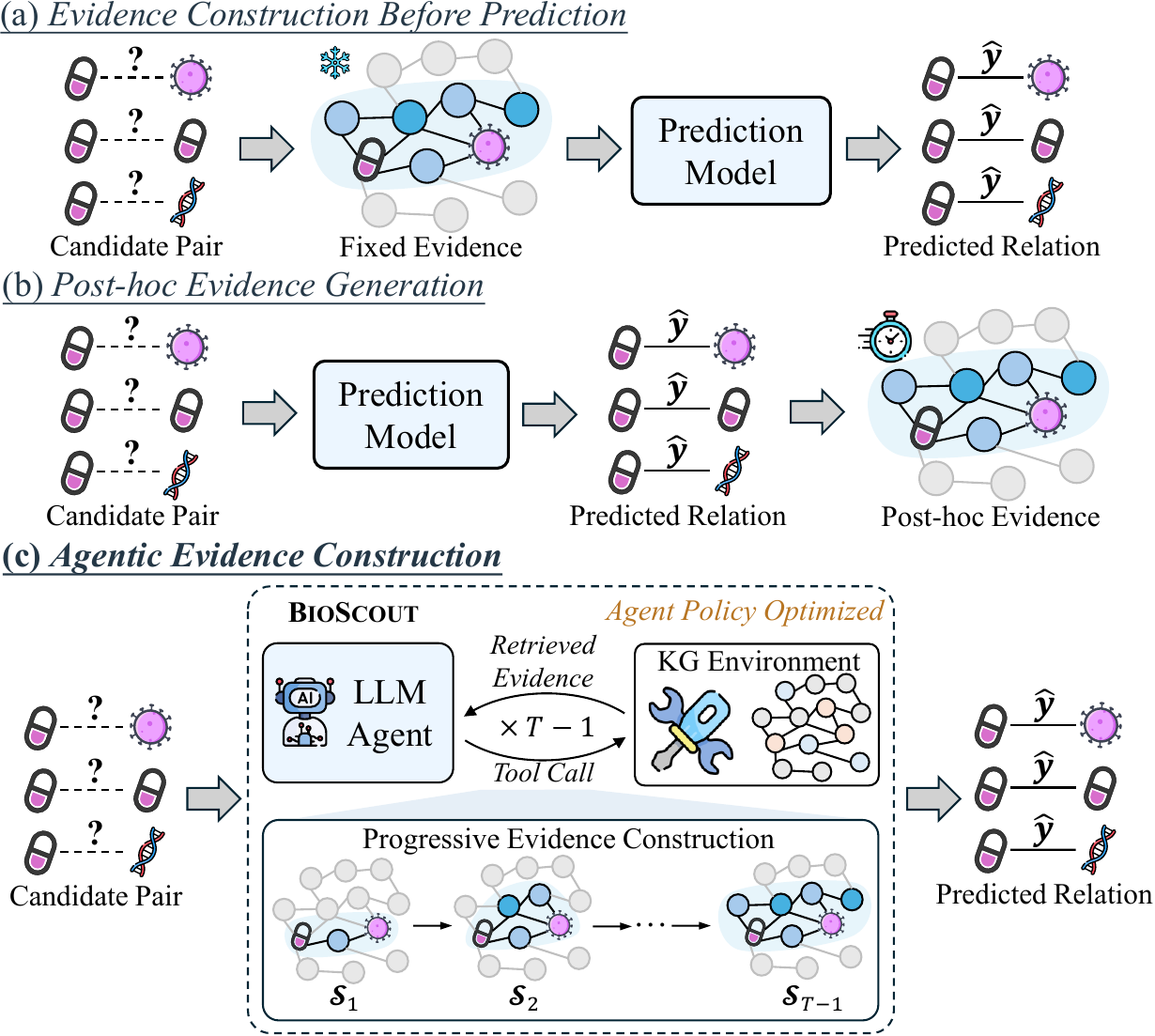}
\caption{Evidence construction paradigms for biomedical KG link prediction: (a) fixed evidence constructed before prediction; (b) post-hoc evidence generated after prediction; and \textbf{(c)} \textbf{\ours}, which integrates multi-turn evidence acquisition with relation prediction and optimizes the shared policy over complete trajectories.}
\label{fig:intro}
\end{figure}

To provide biomedical KG link predictors with query-relevant graph evidence, most existing methods follow two main paradigms, as illustrated in Figure~\ref{fig:intro}. Pre-prediction methods retrieve paths, select subgraphs, or learn to extract evidence and provide the resulting graph context as fixed input; LLM-based variants typically verbalize this context as text. Post-hoc methods instead generate explanations after scoring the candidate link \citep{yu2021sumgnn,xie2026informative,abdullahi2025kpaths,huang2024foundation}. Although both paradigms produce query-specific evidence, the evidence scope is specified outside the predictor's reasoning process. Fixed evidence cannot be revised in response to intermediate observations, whereas post-hoc evidence cannot influence the prediction it explains. This limitation is particularly acute for inductive queries involving novel drugs or candidate targets \citep{rao2022communicative}, where missing multi-hop context cannot be recovered during reasoning. Jointly controlling evidence acquisition, interaction stopping, and multi-class typed relation prediction over heterogeneous biomedical KGs therefore remains an open challenge.

To address this gap, we propose \textbf{\ours}, an LLM agent for biomedical KG link prediction that autonomously selects which graph regions to explore and refines its evidence acquisition over multiple turns. Given a query between two biomedical entities, the agent conditions on accumulated observations to select a KG tool and its arguments, decide whether to continue interaction, and eventually predict the relation label \citep{yao2023react,shen2026ddiagents}. We design two complementary tools that expose relation-diverse connecting paths and type-matched structural analogies, enabling the agent to combine heterogeneous multi-hop connectivity with transferable relational patterns. The acquired evidence forms an inspectable prediction-time subgraph, while the tool calls and observations constitute a traceable interaction trajectory. The shared policy is optimized directly against the final prediction outcome, making evidence acquisition a prediction-time decision jointly learned with interaction stopping and relation prediction. Training proceeds through continued pretraining (CPT), supervised fine-tuning (SFT), and Group Relative Policy Optimization (GRPO).

\begin{figure*}[t!]
\centering
\includegraphics[width=0.8\textwidth]{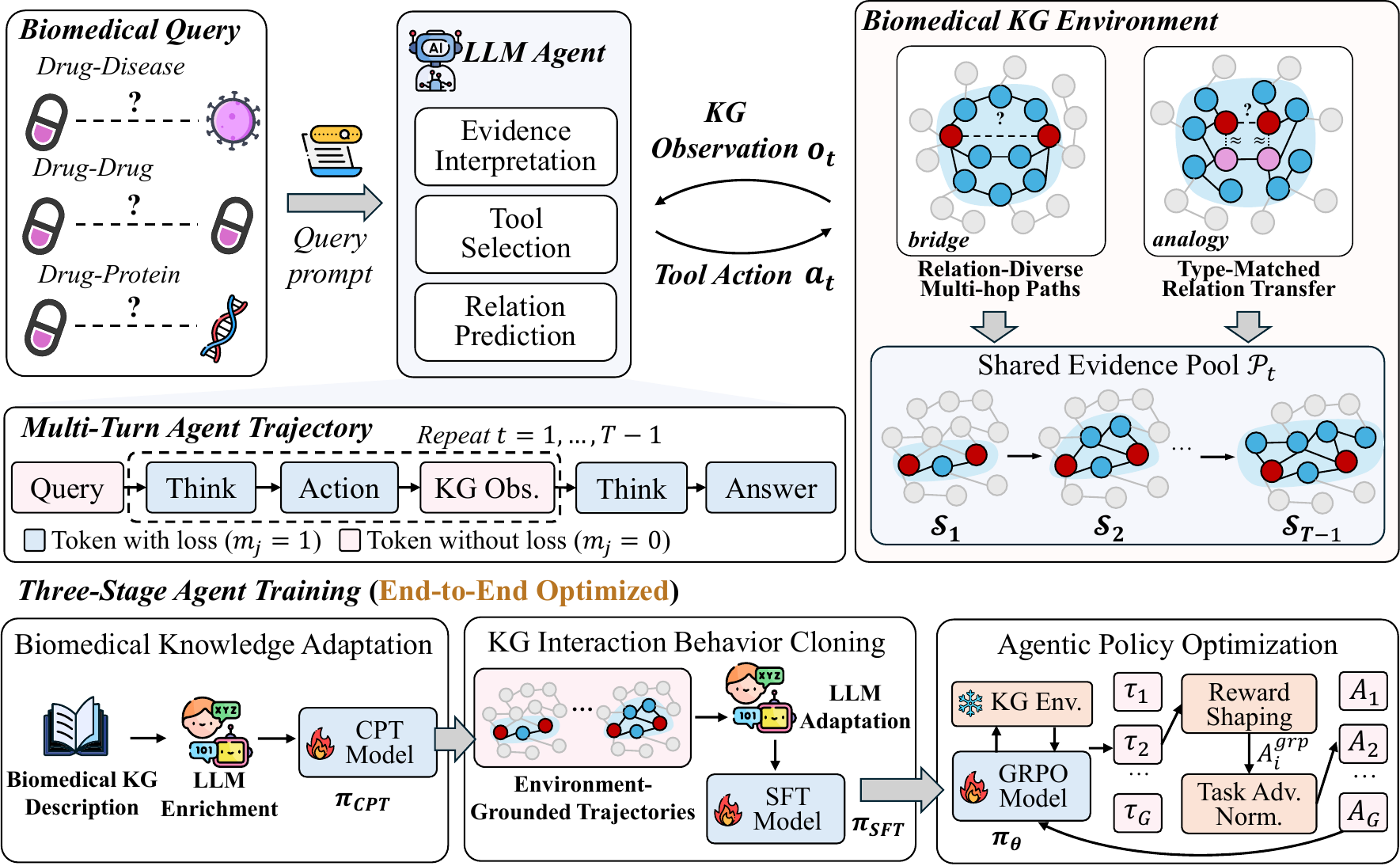}
\caption{Overview of \ours{}. The agent interacts with a biomedical KG over multiple turns, progressively constructs prediction-time evidence, and predicts the target relation. The shared policy is trained through biomedical knowledge adaptation, executable tool-use initialization, and outcome-driven policy optimization.}
\label{fig:framework}
\end{figure*}
Our main contributions are summarized as follows:
\begin{itemize}
    \item We introduce an agentic framework for biomedical KG link prediction that enables an LLM to acquire query-relevant graph evidence through multi-turn interaction.
    \item We design two complementary biomedical KG tools that expose relation-diverse connecting paths and type-matched structural analogies, and train the agent via CPT, SFT, and GRPO to construct inspectable evidence subgraphs and traceable interaction trajectories.
    \item Experiments on three public benchmarks show that \textbf{\ours} outperforms all baselines, while a single checkpoint consistently outperforms same-scale LLM baselines across heterogeneous PrimeKG tasks. Further analyses confirm that the acquired evidence is query-aligned, prediction-relevant, and traceable.
\end{itemize}

\section{Related Work}
\subsection{Biomedical KG Link Prediction}
Biomedical KGs integrate entities and typed relations from resources such as DrugBank, Hetionet, PharmKG, and PrimeKG for drug repurposing, drug--drug interaction (DDI) assessment, target discovery, and synthetic-lethality prediction \citep{wishart2018drugbank,zitnik2018modeling,zheng2021pharmkg,chandak2023building}. Existing predictors are mainly structural, spanning KG embeddings, relation-aware message passing, and path- or subgraph-based reasoning \citep{schlichtkrull2018rgcn,teru2020grail,hu2026biopathnet}, as well as contrastive and self-supervised learning over biomedical networks and chemical graphs \citep{fan2023nckge,xie2024migcn,xie2024reake}. Notably, CoSMIG learns communicative subgraph representations for multi-relational inductive drug--gene prediction \citep{rao2022communicative}, while complementary studies incorporate multi-scale molecular and multimodal phenotypic signals \citep{rao2024variational,rao2025quadruple,lin2026vlsr,lin2026kernel}. Although structural KG predictors capture topology effectively, they remain bounded by KG-encoded relations, offer limited inspectable evidence, and often degrade on endpoints unseen under task-specific supervision. These limitations motivate LLM-based approaches with richer biomedical semantics and human-readable evidence.
\subsection{Evidence-Grounded and Agentic KG Reasoning}
Because LLMs cannot process an entire KG directly, recent methods expose query-specific graph evidence at different stages. Upstream approaches retrieve or learn paths and subgraphs as fixed context, including SumGNN, KnowDDI, K-Paths, DrKGC, and DBR-X \citep{yu2021sumgnn,wang2024knowddi,abdullahi2025kpaths,xiao2025drkgc,gonzalezcavazos2026dbrx}, mirroring retrieval-based knowledge selection in multimodal pretraining \citep{rao2023reavl}. Post-hoc approaches, such as TxGNN and REx, generate explanations after link scoring \citep{huang2024foundation,nunes2025rewarding}. Both paradigms highlight explicit graph evidence, but their evidence scope is externally specified and cannot adapt to intermediate observations.

Recent work brings reinforcement learning and multi-turn interaction to graph reasoning. RISE-DDI uses deep reinforcement learning to iteratively extract DDI subgraphs alongside molecular features \citep{xie2026informative}, yet relies on a dedicated graph predictor rather than an observation-conditioned LLM policy. Among interactive LLM agents, Think-on-Graph traverses KGs and Graph-R1 retrieves over document hypergraphs for question answering, KARL applies online reinforcement learning to multi-turn knowledge-intensive tasks, and AgentGL explores text-attributed graphs for node classification and binary link prediction \citep{sun2024tog,sun2026karl,luo2026graphr1,sun2026agentgl}. In contrast, \textbf{\ours{}} addresses multi-class typed relation prediction over heterogeneous biomedical KGs under query-edge masking and label-independent evidence access, pairing \textsc{Bridge} and \textsc{Analogy} with an LLM policy that jointly controls tool selection, arguments, stopping, and terminal prediction.

\section{Methodology}
\subsection{Problem Formulation}
\label{sec:problem-formulation}
We study evidence-grounded biomedical KG link prediction in a candidate-pair setting. Let $\mathcal{G}=(\mathcal{V},\mathcal{R},\mathcal{E})$ denote a biomedical knowledge graph, where $\mathcal{V}$, $\mathcal{R}$, and $\mathcal{E}\subseteq\mathcal{V}\times\mathcal{R}\times\mathcal{V}$ are the sets of entities, relation types, and observed triples. Let $\mathcal{T}$ be the set of entity types and $\phi:\mathcal{V}\rightarrow\mathcal{T}$ map each entity to its type. For task $k$, $s_k$ specifies the target-link semantics and $\mathcal{Y}_k$ denotes the label space. Each instance is $(q,y^\star)$, where $q=(h,t,s_k)$ and $y^\star\in\mathcal{Y}_k$. Given $q$, the agent predicts
\begin{equation}
    \hat{y}
    =
    \arg\max_{y\in\mathcal{Y}_k}
    p_\theta(y\mid q,\mathcal{G}_q),
    \label{eq:link-prediction}
\end{equation}
where $\mathcal{G}_q=(\mathcal{V},\mathcal{R},\mathcal{E}\setminus\mathcal{H}_q)$ removes target-revealing query-pair edges and any corresponding inverse edges. During evaluation, all direct edges connecting the endpoints of held-out test queries are removed before indexing in addition to session-level masking $\mathcal{H}_q$. The agent accesses $\mathcal{G}_q$ only through evidence tools, producing a multi-turn trajectory of reasoning, actions, observations, and a terminal label that induces $p_\theta$.

\subsection{\ours{} Framework}
Figure~\ref{fig:framework} presents an overview of \ours{}. Given a biomedical link query, an LLM policy $\pi_\theta$ selects an evidence tool based on accumulated observations and decides whether to continue interaction or terminate with a relation label.

The initial context $x_1$ contains the query $q$ and label space $\mathcal{Y}_k$, with $\mathcal{P}_0=\emptyset$. At each nonterminal turn $t$,
\begin{equation}
a_t\sim\pi_\theta(\cdot\mid x_t),
\qquad
(\mathcal{P}_t,o_t)
=
\mathrm{Env}(\mathcal{P}_{t-1},a_t;\mathcal{G}_q),
\label{eq:agent-interaction}
\end{equation}
where $\mathcal{P}_t$ is the accumulated evidence collection and $o_t$ is the environment observation. The context is updated as $x_{t+1}=x_t\oplus(a_t,o_t)$, where $\oplus$ denotes sequence concatenation, and the evidence units in $\mathcal{P}_t$ form the policy-visible subgraph $\mathcal{S}_t$.

At terminal turn $T$, the policy emits $\hat{y}\in\mathcal{Y}_k$, yielding the trajectory $\tau=(q,(a_t,o_t)_{t=1}^{T-1},\hat{y})$ and final evidence subgraph $\mathcal{S}_\tau=\mathcal{S}_{T-1}$. Conditioning each action on prior observations enables progressive evidence acquisition across turns. We train the policy in three stages: biomedical knowledge adaptation through CPT on KG-derived descriptions, KG interaction behavior cloning through SFT on environment-grounded trajectories, and agentic policy optimization through GRPO with reward shaping and task-specific advantage normalization. The KG environment and evidence tools remain fixed during interaction training.
\subsection{Biomedical KG Environment and Evidence Tools}

All evidence tools operate on $\mathcal{G}_q$ using fixed, label-independent retrieval and ranking procedures that return a bounded set of typed evidence units with verbalized relation semantics, while the policy selects the tool, its arguments, and when to stop.

\subsubsection{Bridge.}
For query endpoints $(h,t)$, \textsc{Bridge} takes a policy-selected hop budget $L\leq L_{\max}$ and retrieves candidate paths of at most $L$ hops between them in the query-visible graph $\mathcal{G}_q$. A path is represented as $p=(v_0,r_1,v_1,\ldots,r_\ell,v_\ell)$, where $v_0=h$, $v_\ell=t$, and $\ell\leq L$. Its relation signature is $\sigma(p)=(\bar{r}_1,\ldots,\bar{r}_\ell)$, where $\bar{r}_i$ denotes the normalized relation label of the $i$-th traversal, including its direction when applicable. Paths with the same signature are grouped, and the path with the lowest mean internal-node degree is retained as a deterministic representative. Signature groups are ranked to prioritize shorter paths, greater group support, and lower representative hub burden, where support is the number of paths in the group and hub burden is the mean degree of the representative's internal nodes. Signature-based grouping reduces redundant indirect routes while preserving relation-diverse biomedical connectivity.

\subsubsection{Analogy.}
\textsc{Analogy} retrieves type-consistent entities with visible neighborhood structures similar to selected query endpoints. Its anchor parameter $\alpha\in\{\textsc{head},\textsc{tail},\textsc{both}\}$ determines whether the tool operates on $h$, $t$, or both endpoints. For an anchor entity $v$, each visible incident edge $(v,r,u)\in\mathcal{E}\setminus\mathcal{H}_q$ defines a neighborhood feature $f=(\bar{r},u)$, where $\bar{r}$ is the normalized traversal relation, and $\mathcal{F}(v)$ denotes the resulting feature profile. For anchor type $\tau=\phi(v)$, each feature $f=(\bar{r},u_f)$ is assigned the weight
\begin{equation}
w_{\tau}(f)
=
\frac{
\log\!\left(\frac{N_{\tau}+1}{n_{\tau}(f)+1}\right)+1
}{
\log\!\left(\deg_q(u_f)+2\right)
},
\label{eq:analogy-weight}
\end{equation}
where $N_{\tau}$ is the number of type-$\tau$ entities, $n_{\tau}(f)$ counts the type-$\tau$ entities containing feature $f$, and $\deg_q(u_f)$ is the degree of $u_f$ in $\mathcal{G}_q$. This weighting emphasizes features that are discriminative within the anchor type while reducing the influence of high-degree neighbors. We retain the $K$ highest-weight anchor features, denoted by $\mathcal{F}_K(v)$, where $K$ is a fixed feature budget, and rank candidates $v'$ satisfying $\phi(v')=\tau$ using anchor-conditioned weighted Jaccard similarity:
\begin{equation}
    \operatorname{sim}(v,v')
    =
    \frac{
    \sum_{f\in\mathcal{F}_K(v)\cap\mathcal{F}(v')}
    w_{\tau}(f)
    }{
    \sum_{f\in\mathcal{F}_K(v)\cup\mathcal{F}(v')}
    w_{\tau}(f)
    }.
    \label{eq:analogy-similarity}
\end{equation}
The tool returns the highest-ranked same-type entities together with their shared visible neighborhood features and associated relation-transfer witnesses drawn exclusively from registered training relations. When $\alpha=\textsc{both}$, retrieval is performed independently for the two query endpoints.

\subsubsection{Shared Evidence Pool.}
At turn $t$, candidate evidence units returned by \textsc{Bridge} and \textsc{Analogy} are merged with the previously retained evidence in $\mathcal{P}_{t-1}$. After removing exact duplicates, candidates are greedily admitted under fixed capacity (up to 33 directed facts) and endpoint-coverage constraints using a structural score that combines mask-aware Personalized PageRank (PPR) relevance, structural compactness, and novelty relative to the retained evidence. Newly admitted units are serialized into the observation $o_t$, while the union of all retained units forms the policy-visible evidence subgraph $\mathcal{S}_t$.

\subsection{Three-Stage Agent Training}

We train \ours{} in three stages, progressing from biomedical knowledge adaptation to executable KG interaction and agentic policy optimization. All parameter updates use training-split data only, with gold labels excluded from policy-visible interaction prompts and all KG observations returned by the query-masked environment.

\subsubsection{Stage I: Biomedical Knowledge Adaptation.}
General-purpose LLMs are not explicitly adapted to the biomedical terminology and typed relational semantics encoded in biomedical KGs. We therefore perform CPT before learning KG interaction behavior. The CPT corpus is constructed from training-side entity descriptions, relation definitions, and background-KG metadata (excluding unseen test entities and masked target edges). For records with limited textual metadata, a teacher LLM expands the available fields into fluent descriptions constrained by the source records. Generated descriptions are retained only after consistency checks against the original metadata. Optimizing the standard causal language-modeling objective yields $\pi_{\mathrm{CPT}}$.

\subsubsection{Stage II: KG Interaction Behavior Cloning.}
Starting from $\pi_{\mathrm{CPT}}$, we use SFT to initialize executable multi-turn KG interaction. For each training query, a teacher LLM (e.g., DeepSeek-V4-Pro) samples trajectories with varied tool choices, anchors, and lengths, executing all calls in the query-masked environment. Gold labels are appended only after interaction as terminal supervision, and the teacher refines the reasoning while preserving tool actions and observations.

For each demonstration $z\sim\mathcal{D}_{\mathrm{SFT}}$, we optimize
\begin{equation}
    \mathcal{L}_{\mathrm{SFT}}
    =-\mathbb{E}_{z}\!\left[
    \frac{1}{M_z}\sum_{j=1}^{|z|}
    m_j\log\pi_\theta(z_j\mid z_{<j})
    \right].
    \label{eq:sft-objective}
\end{equation}
Here, $m_j$ masks system instructions, queries, and KG observations, and $M_z=\sum_j m_j$ normalizes over agent-generated reasoning, action, and prediction tokens. The resulting policy $\pi_{\mathrm{SFT}}$ follows the structured interaction protocol while retaining flexibility in tool-use trajectories.

\subsubsection{Stage III: Agentic Policy Optimization.}
Starting from $\pi_{\mathrm{SFT}}$, we optimize the shared policy through GRPO in the query-masked KG environment \citep{shao2024deepseekmath}. For each query, the old policy $\pi_{\theta_{\mathrm{old}}}$ samples $G$ multi-turn trajectories. Across a rollout batch, let $\{\tau_i\}_{i=1}^{M}$ denote all sampled trajectories, and let $q_i$ and $k(i)$ denote the query and task associated with $\tau_i$. A trajectory with terminal prediction $\hat y_i$ receives
\begin{equation}
    R_i =
    r_{\mathrm{task}}(\hat y_i,y_i^\star)
    -\lambda_{\mathrm{inv}}c_{\mathrm{inv}}(\tau_i)
    -\lambda_{\mathrm{tr}}
    \mathbf{1}_{\mathrm{trunc}}(\tau_i),
    \label{eq:agent-reward}
\end{equation}
where $r_{\mathrm{task}}$ is a binary correctness reward after deterministic task-specific parsing, $c_{\mathrm{inv}}$ counts invalid structured actions, and $\mathbf{1}_{\mathrm{trunc}}$ indicates horizon truncation. The coefficients $\lambda_{\mathrm{inv}},\lambda_{\mathrm{tr}}\geq0$ control the corresponding penalties.

GRPO first computes the query-group-relative advantage $A_i^{\mathrm{grp}}=(R_i-\mu_{q_i})/(\sigma_{q_i}+\delta)$, where $\mu_{q_i}$ and $\sigma_{q_i}$ are the reward statistics of the $G$ trajectories sampled for query $q_i$, and $\delta>0$ ensures numerical stability. To reduce task-wise variation in advantage scale during unified training, we further normalize the group-relative advantages within each task in the current rollout batch:
\begin{equation}
    A_i =
    \frac{A_i^{\mathrm{grp}}-\mu_{k(i)}}
    {\sigma_{k(i)}+\delta},
    \label{eq:task-advantage}
\end{equation}
where $\mu_{k(i)}$ and $\sigma_{k(i)}$ are the mean and standard deviation of the group-relative advantages associated with task $k(i)$. This task-level normalization balances policy updates across heterogeneous biomedical tasks.

Let $z_{i,t}$ denote the $t$-th policy-generated token in $\tau_i$, let $T_i$ be the number of such tokens, and let $N=\sum_{i=1}^{M}T_i$. With likelihood ratio $\rho_{i,t}=\pi_\theta(z_{i,t}\mid c_{i,t})/\pi_{\theta_{\mathrm{old}}}(z_{i,t}\mid c_{i,t})$, we optimize
\begin{equation}
  \begin{aligned}
  \mathcal{J}(\theta)
  ={}&
  \mathbb{E}\Bigg[
  \frac{1}{N}
  \sum_{i=1}^{M}
  \sum_{t=1}^{T_i}
  \Bigg[
  \min\Bigl(
  \rho_{i,t}A_i,\,
  \operatorname{clip}\Bigl(\rho_{i,t},
  \\[-0.2ex]
  &\hspace{0.5em}
  1-\epsilon_{\mathrm{low}},\,
  1+\epsilon_{\mathrm{high}}\Bigr)
  A_i
  \Bigr)
  -\beta d_{\mathrm{KL},i,t}
  \Bigg]\Bigg].
  \end{aligned}
  \label{eq:grpo-objective}
\end{equation}
Here, $c_{i,t}$ is the interaction context for token $z_{i,t}$, $\pi_{\theta_{\mathrm{old}}}$ is the behavior policy used to collect the rollout batch, and $d_{\mathrm{KL},i,t}$ is the token-level $k_3$ estimator that regularizes the current policy toward the frozen reference policy $\pi_{\mathrm{ref}}=\pi_{\mathrm{SFT}}$. The coefficient $\beta$ controls the regularization strength. We use $\epsilon_{\mathrm{high}}>\epsilon_{\mathrm{low}}$ to permit a wider upper-ratio update range for positive-advantage tokens. The objective jointly optimizes reasoning, tool and argument selection, interaction stopping, and terminal relation prediction.

\section{Experiments}
\begin{table}[t!]
  \centering
  \begingroup
  \small
  \setlength{\tabcolsep}{1.6pt}
  \begin{tabularx}{\columnwidth}{@{}Xrrrrrr@{}}
    \toprule
    Dataset/Task & \#Rel. & Train & Val & Test & 1U (\%) & 2U (\%) \\
    \midrule
    \multicolumn{7}{@{}l@{}}{\itshape Biomedical Benchmarks} \\
    \midrule
    DrugBank
      & 86 & 99,283 & 2,000 & 31,984 & 99.97 & 0.03 \\
    PharmaDB
      & 3 & 894 & 129 & 252 & 80.56 & 19.44 \\
    DDInter
      & 3 & 73,347 & 1,000 & 19,439 & 93.99 & 5.93 \\
    \midrule
    \multicolumn{7}{@{}l@{}}{\itshape PrimeKG Tasks} \\
    \midrule
    Drug--disease
      & 3 & 2,400 & 60 & 660 & 0.00 & 100.00 \\
    Drug--drug
      & 3 & 2,400 & 60 & 660 & 0.00 & 100.00 \\
    Drug--protein
      & 3 & 2,400 & 60 & 660 & 0.00 & 100.00 \\
    \bottomrule
  \end{tabularx}
  \endgroup
  \caption{Statistics of the supervised query sets. 1U and 2U denote test queries with exactly one or both endpoints unseen under task-specific supervision; the remaining queries have both endpoints seen.}
  \label{tab:data-statistics}
\end{table}

\begin{table*}[t!]
  \centering
  \small
  \setlength{\tabcolsep}{1.8pt}
  \newcommand{\seedstd}[1]{\(\pm#1\)}
  \begin{tabular}{@{}ll*{8}{c}@{}}
    \toprule
    \multirow{2}{*}{\textbf{Method}}
      & \multirow{2}{*}{\textbf{Model}}
      & \multicolumn{2}{c}{\textbf{DrugBank}}
      & \multicolumn{2}{c}{\textbf{PharmaDB}}
      & \multicolumn{2}{c}{\textbf{DDInter}}
      & \multicolumn{2}{c}{\textbf{Average}} \\
    \cmidrule(lr){3-4}
    \cmidrule(lr){5-6}
    \cmidrule(lr){7-8}
    \cmidrule(l){9-10}
      &
      & \textbf{ACC (\%)} & \textbf{F1 (\%)}
      & \textbf{ACC (\%)} & \textbf{F1 (\%)}
      & \textbf{ACC (\%)} & \textbf{F1 (\%)}
      & \textbf{ACC (\%)} & \textbf{F1 (\%)} \\
    \midrule
    \multirow{3}{*}{Graph-based}
      & R-GCN
      & 27.13\seedstd{0.49} & 11.93\seedstd{1.29}
      & 34.52\seedstd{1.19} & 22.69\seedstd{1.57}
      & 60.79\seedstd{0.54} & 39.19\seedstd{1.27}
      & 40.81 & 24.60 \\
      & GraIL
      & 19.34\seedstd{0.52} & 12.00\seedstd{1.52}
      & 34.92\seedstd{1.19} & 22.90\seedstd{1.56}
      & 65.84\seedstd{0.52} & 38.09\seedstd{1.25}
      & 40.03 & 24.33 \\
      & SumGNN
      & 16.64\seedstd{0.36} & 10.78\seedstd{1.08}
      & 29.37\seedstd{1.19} & 20.10\seedstd{1.54}
      & 61.25\seedstd{0.56} & 38.50\seedstd{1.25}
      & 35.75 & 23.13 \\
    \midrule
    \multirow{4}{*}{Single LLM}
      & Qwen2.5-3B
      & 3.78\seedstd{0.34} & 1.64\seedstd{0.27}
      & 45.24\seedstd{1.19} & 50.86\seedstd{1.05}
      & 32.06\seedstd{0.52} & 27.39\seedstd{1.40}
      & 27.03 & 26.63 \\
      & Qwen2.5-7B
      & 7.31\seedstd{0.61} & 2.88\seedstd{0.58}
      & 56.35\seedstd{0.79} & 51.31\seedstd{0.89}
      & 36.73\seedstd{0.42} & 29.22\seedstd{1.46}
      & 33.46 & 27.80 \\
      & Tx-Gemma-9B\textsuperscript{$\ddagger$}
      & 31.43\seedstd{0.00} & 0.85\seedstd{0.00}
      & 67.86\seedstd{0.00} & 65.40\seedstd{0.00}
      & 16.73\seedstd{0.00} & 16.75\seedstd{0.00}
      & 38.67 & 27.67 \\
      & Qwen2.5-14B\textsuperscript{$\ddagger$}
      & 31.53\seedstd{0.00} & 0.61\seedstd{0.00}
      & 58.33\seedstd{0.00} & 57.91\seedstd{0.00}
      & 19.76\seedstd{0.00} & 18.36\seedstd{0.00}
      & 36.54 & 25.63 \\
    
    \midrule
    \multirow{4}{*}{K-Paths}
      & Qwen2.5-3B
      & 10.91\seedstd{0.83} & 8.96\seedstd{1.14}
      & 50.79\seedstd{1.19} & 44.79\seedstd{1.24}
      & 56.16\seedstd{0.59} & 46.57\seedstd{1.63}
      & 39.29 & 33.44 \\
      & Qwen2.5-7B
      & 37.46\seedstd{1.07} & 28.56\seedstd{1.79}
      & 67.86\seedstd{0.80} & 59.37\seedstd{0.86}
      & 61.34\seedstd{0.72} & 46.66\seedstd{1.72}
      & 55.55 & 44.86 \\
      & Tx-Gemma-9B\textsuperscript{$\ddagger$}
      & \underline{53.38}\seedstd{0.00} & 41.05\seedstd{0.00}
      & \underline{70.63}\seedstd{0.00} & \underline{66.04}\seedstd{0.00}
      & 56.73\seedstd{0.00} & 45.94\seedstd{0.00}
      & \underline{60.25} & \underline{51.01} \\
      & Qwen2.5-14B\textsuperscript{$\ddagger$}
      & 49.12\seedstd{0.00} & \underline{41.76}\seedstd{0.00}
      & 65.08\seedstd{0.00} & 58.18\seedstd{0.00}
      & \underline{66.25}\seedstd{0.00} & \underline{49.16}\seedstd{0.00}
      & 60.15 & 49.70 \\
    \midrule
    \rowcolor{gray!20}
    \textbf{\ours{}}
      & Qwen2.5-3B
      & \textbf{61.99}\seedstd{0.91} & \textbf{48.75}\seedstd{1.96}
      & \textbf{71.83}\seedstd{0.80} & \textbf{71.14}\seedstd{0.82}
      & \textbf{73.75}\seedstd{0.58} & \textbf{49.36}\seedstd{1.10}
      & \textbf{69.19} & \textbf{56.42} \\
    \midrule
    \multicolumn{2}{@{}l}{\itshape $\Delta$ vs. best 3B LLM (pp)}
      & +51.08 & +39.79
      & +21.04 & +20.28
      & +17.59 & +2.79
      & +29.90 & +22.98 \\
    \multicolumn{2}{@{}l}{\itshape $\Delta$ vs. reported 9B/14B (pp)}
      & +8.61 & +6.99
      & +1.20 & +5.10
      & +7.50 & +0.20
      & +8.94 & +5.41 \\
    \bottomrule
  \end{tabular}
  \caption{Performance on three biomedical benchmarks. Locally reproduced results are mean$\pm$SD over three seeds. \textsuperscript{$\ddagger$} marks K-Paths paper results ($\pm$0.00 indicates unavailable SD). Bold and underlined values denote the best and second-best results, respectively. In the final two rows, each benchmark column reports the gain over the strongest baseline in that column, and Average compares against the highest-average baseline in each group.}
  \label{tab:benchmark-main}
\end{table*}

\subsection{Experimental Setup}

\subsubsection{Datasets.}
We evaluate \ours{} on three tasks from PrimeKG \citep{chandak2023building} and three public biomedical benchmarks: PharmacotherapyDB (PharmaDB) \citep{abdullahi2025kpaths}, DDInter \citep{xiong2022ddinter}, and DrugBank \citep{wishart2018drugbank}. The PrimeKG tasks cover drug--disease relations, drug--drug severity, and drug--protein roles, while the public benchmarks evaluate drug--disease and drug--drug relations under distinct label spaces, sharing Hetionet as the background KG. Table~\ref{tab:data-statistics} summarizes the label spaces, dataset splits, and test-time endpoint novelty.

\subsubsection{Baselines.}
We compare \ours{} against representative graph-based and LLM-based baselines. R-GCN performs relation-aware message passing, GraIL reasons over enclosing subgraphs, and SumGNN summarizes query-specific KG neighborhoods \citep{schlichtkrull2018rgcn,teru2020grail,yu2021sumgnn}. In Table~\ref{tab:benchmark-main}, all three operate on query-local subgraphs capped at 33 directed facts to match the \ours{} evidence-pool capacity, and we further evaluate uncapped and recent graph baselines on DrugBank. Among LLM-based methods, Single LLM predicts directly from the query without graph evidence, whereas K-Paths augments prediction with statically retrieved KG paths \citep{abdullahi2025kpaths}. We reproduce both as frozen Qwen2.5-3B/7B-Instruct baselines for parameter-matched comparisons and also compare against a training-matched 3B K-Paths variant. For reference, Table~\ref{tab:benchmark-main} includes the published Tx-Gemma-9B-chat and Qwen2.5-14B-Instruct results from K-Paths.

\subsubsection{Experimental Settings.}
We use Qwen2.5-3B-Instruct and Qwen2.5-7B-Instruct as backbones \citep{yang2024qwen25}. Within each benchmark, all locally reproduced methods share the same test queries, label spaces, and query-masked KG. For \textsc{Bridge}, we set $L_{\max}=3$ and retain up to six candidate paths. CPT and SFT use a learning rate of $5\times10^{-6}$, while GRPO uses 16 rollouts per query across all datasets, with a temperature of $0.8$. LLM experiments run on up to 8 NVIDIA A800 (80GB) GPUs, whereas each graph baseline uses a single GPU. Additional training and interaction settings are provided in the extended version.

\subsection{Results and Analysis}
We organize the evaluation around four research questions:
\textbf{RQ1:} How effective is \ours{} across biomedical benchmarks?
\textbf{RQ2:} Can one shared checkpoint handle heterogeneous biomedical KG tasks?
\textbf{RQ3:} Which training stages and evidence-acquisition components drive the gains?
\textbf{RQ4:} Are the predictions evidence-grounded, interpretable, and traceable?

\begin{table}[t]
  \centering
  \small
  {
    \setlength{\tabcolsep}{1.0pt}
    \begin{tabularx}{\columnwidth}{
      @{}
      >{\raggedright\arraybackslash}p{0.25\columnwidth}
      *{6}{C}
      @{}
    }
      \toprule
      \textbf{Method}
        & \multicolumn{2}{c}{\textbf{Drug--Protein}}
        & \multicolumn{2}{c}{\textbf{Drug--Disease}}
        & \multicolumn{2}{c}{\textbf{DDI}} \\
      \cmidrule(lr){2-3}
      \cmidrule(lr){4-5}
      \cmidrule(l){6-7}
        & \multicolumn{1}{c}{\textbf{ACC}}
        & \multicolumn{1}{c}{\textbf{F1}}
        & \multicolumn{1}{c}{\textbf{ACC}}
        & \multicolumn{1}{c}{\textbf{F1}}
        & \multicolumn{1}{c}{\textbf{ACC}}
        & \multicolumn{1}{c}{\textbf{F1}} \\
      \midrule
      \multicolumn{7}{@{}l@{}}{\itshape Graph-based Methods} \\
      \midrule
      R-GCN
        & 87.73 & 87.55
        & 52.10 & 51.96
        & 33.18 & 32.42 \\
      GraIL
        & 89.12 & 88.97
        & 54.38 & 54.72
        & 34.55 & 33.94 \\
      \midrule
      \multicolumn{7}{@{}l@{}}{\itshape LLM-based (Qwen2.5-3B-Instruct)} \\
      \midrule
      Single LLM
        & 82.27 & 82.45
        & 34.55 & 34.54
        & \underline{36.82} & \underline{36.03} \\
      K-Paths
        & \underline{84.09} & \underline{84.24}
        & \underline{45.45} & \underline{47.33}
        & 33.03 & 34.07 \\
      \textbf{\ours{}}
        & \textbf{85.91} & \textbf{86.13}
        & \textbf{56.21} & \textbf{56.49}
        & \textbf{48.94} & \textbf{48.99} \\
      \midrule
      \multicolumn{7}{@{}l@{}}{\itshape LLM-based (Qwen2.5-7B-Instruct)} \\
      \midrule
      Single LLM
        & 90.61 & 90.73
        & 45.00 & 44.49
        & 33.03 & 22.33 \\
      K-Paths
        & \underline{90.76} & \underline{90.88}
        & \underline{52.27} & \underline{51.82}
        & \underline{34.85} & \underline{33.76} \\
      \textbf{\ours{}}
        & \textbf{94.24} & \textbf{94.26}
        & \textbf{60.30} & \textbf{56.54}
        & \textbf{51.06} & \textbf{51.02} \\
      \bottomrule
    \end{tabularx}
  }
  \caption{ACC and Macro-F1 (\%) on PrimeKG. Bold and underlined values denote the best and second-best LLM results per backbone, respectively.}
  \label{tab:primekg-main}
\end{table}

\begin{table}[t]
  \centering
  \small
  {
    \setlength{\tabcolsep}{1.0pt}
    \newcommand{\ablcell}[1]{\makebox[2.65em][r]{#1}}
    \begin{tabularx}{\columnwidth}{
      @{}
      >{\raggedright\arraybackslash}p{0.25\columnwidth}
      *{6}{C}
      @{}
    }
      \toprule
      \textbf{Setting}
        & \multicolumn{2}{c}{\textbf{DrugBank}}
        & \multicolumn{2}{c}{\textbf{PharmaDB}}
        & \multicolumn{2}{c}{\textbf{DDInter}} \\
      \cmidrule(lr){2-3}
      \cmidrule(lr){4-5}
      \cmidrule(l){6-7}
        & \textbf{ACC} & \textbf{F1}
        & \textbf{ACC} & \textbf{F1}
        & \textbf{ACC} & \textbf{F1} \\
      \midrule
      \textbf{\ours{}}
        & \ablcell{\textbf{61.99}} & \ablcell{\textbf{48.75}}
        & \ablcell{\textbf{71.83}} & \ablcell{\textbf{71.14}}
        & \ablcell{\textbf{73.75}} & \ablcell{\textbf{49.36}} \\
      \hspace{0.8em}w/o CPT
        & \ablcell{61.20} & \ablcell{47.90}
        & \ablcell{71.10} & \ablcell{70.35}
        & \ablcell{67.30} & \ablcell{48.58} \\
      \hspace{0.8em}w/o SFT
        & \ablcell{54.73} & \ablcell{39.86}
        & \ablcell{65.87} & \ablcell{63.48}
        & \ablcell{62.84} & \ablcell{46.21} \\
      \hspace{0.8em}w/o GRPO
        & \ablcell{37.03} & \ablcell{25.48}
        & \ablcell{65.87} & \ablcell{60.00}
        & \ablcell{57.58} & \ablcell{43.26} \\
      \hspace{0.8em}Fixed Tools
        & \ablcell{56.18} & \ablcell{41.27}
        & \ablcell{66.67} & \ablcell{64.79}
        & \ablcell{64.11} & \ablcell{46.92} \\
      \hspace{0.8em}base (3B)
        & \ablcell{3.78} & \ablcell{1.64}
        & \ablcell{45.24} & \ablcell{50.86}
        & \ablcell{32.06} & \ablcell{27.39} \\
      \bottomrule
    \end{tabularx}
  }
  \caption{Training-stage and fixed-tool ablations on three biomedical benchmarks. All settings use the same backbone (Qwen2.5-3B-Instruct). Results are reported in ACC and Macro-F1 (\%). Bold values denote the best setting for each metric.}
  \label{tab:training-stage-ablation}
\end{table}

\subsubsection{RQ1: Cross-Benchmark Effectiveness.}
Table~\ref{tab:benchmark-main} reports results on PharmaDB, DDInter, and DrugBank. Under matched 3B backbones, \ours{} outperforms the strongest reproduced LLM baseline by 29.90 ACC and 22.98 Macro-F1 points on average, and surpasses all graph-based baselines across all six benchmark metrics (including +7.91 ACC and +10.17 Macro-F1 over the strongest graph baseline on DDInter). Moreover, the 3B \ours{} exceeds the strongest published 9B/14B K-Paths results by 8.94 ACC and 5.41 Macro-F1 points, demonstrating strong cross-benchmark effectiveness even against 3--5$\times$ larger static-path backbones. On DrugBank, \ours{} (61.99/48.75 ACC/F1) also outperforms a CPT/SFT/GRPO-matched 3B K-Paths baseline (46.37/33.52), uncapped SumGNN-DGL (54.96/39.38), and recent graph baselines (KnowDDI, BioPathNet, and NBFNet).

\subsubsection{RQ2: Unified Prediction across Biomedical KG Tasks.}
Table~\ref{tab:primekg-main} evaluates a single shared checkpoint on Drug--Protein, Drug--Disease, and DDI prediction, which involve different endpoint combinations and relation semantics within the same biomedical KG. At both model scales, \ours{} consistently outperforms the strongest same-scale LLM baseline, with average ACC/Macro-F1 gains of 8.23/8.00 percentage points at 3B and 9.24/8.45 points at 7B. These results show that a single shared policy accommodates heterogeneous endpoint combinations and relation semantics without task-specific checkpoints.

\subsubsection{RQ3: Training and Evidence-Acquisition Contributions.}
\begin{figure}[t]
  \centering
  \includegraphics[width=\columnwidth]{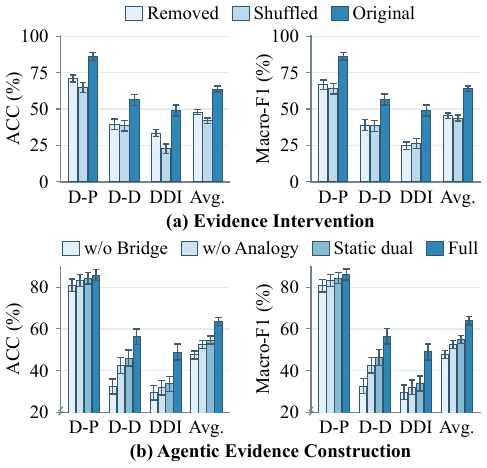}
  \caption{Evidence intervention and agentic evidence construction on PrimeKG (Qwen2.5-3B-Instruct). Error bars denote 95\% confidence intervals; those in (a) are obtained from 10,000 stratified bootstrap samples. D-P and D-D denote Drug--Protein and Drug--Disease.}
  \label{fig:ablation}
\end{figure}

Table~\ref{tab:training-stage-ablation} and Figure~\ref{fig:ablation}(b) isolate the contributions of the training pipeline and evidence-acquisition strategy. Removing CPT causes modest drops on DrugBank and PharmaDB but a 6.45-point ACC drop on DDInter, whereas removing SFT leads to substantially larger drops, confirming the importance of executable interaction initialization. Removing GRPO produces the strongest degradation, particularly on DrugBank, indicating that behavior cloning alone is insufficient to align multi-turn interaction with final relation prediction. Three controls further isolate adaptive navigation. On the three public benchmarks, \ours{} outperforms \emph{Fixed Tools} by 6.87 ACC and 5.42 Macro-F1 points on average, even though Fixed Tools is trained independently with the same 3B backbone and budget using fixed calls. On PrimeKG, it exceeds \emph{Static dual}, which fixes inference tool order and arguments on the same checkpoint, by 8.99 ACC and 9.01 Macro-F1 points, while single-tool ablations confirm \textsc{Bridge}--\textsc{Analogy} complementarity. On DrugBank, \emph{Adaptive-2} and \emph{Query-planned-2} share the same checkpoint, first call, and first observation under matched evidence and token budgets, yet conditioning the second call on the first observation improves ACC and Macro-F1 by 1.90 and 2.20 points, respectively. Across benchmarks, \ours{} averages 2.58 successful tool calls and 3.92 LLM turns per query. On DrugBank, mean latency rises by 18.7\% over Fixed Tools, from 7.80\,s to 9.26\,s, alongside gains of 5.81 ACC and 7.48 Macro-F1 points.

\subsubsection{RQ4: Evidence Grounding, Interpretability, and Traceability.}

\begin{figure}[t]
  \centering
  \includegraphics[width=\columnwidth]{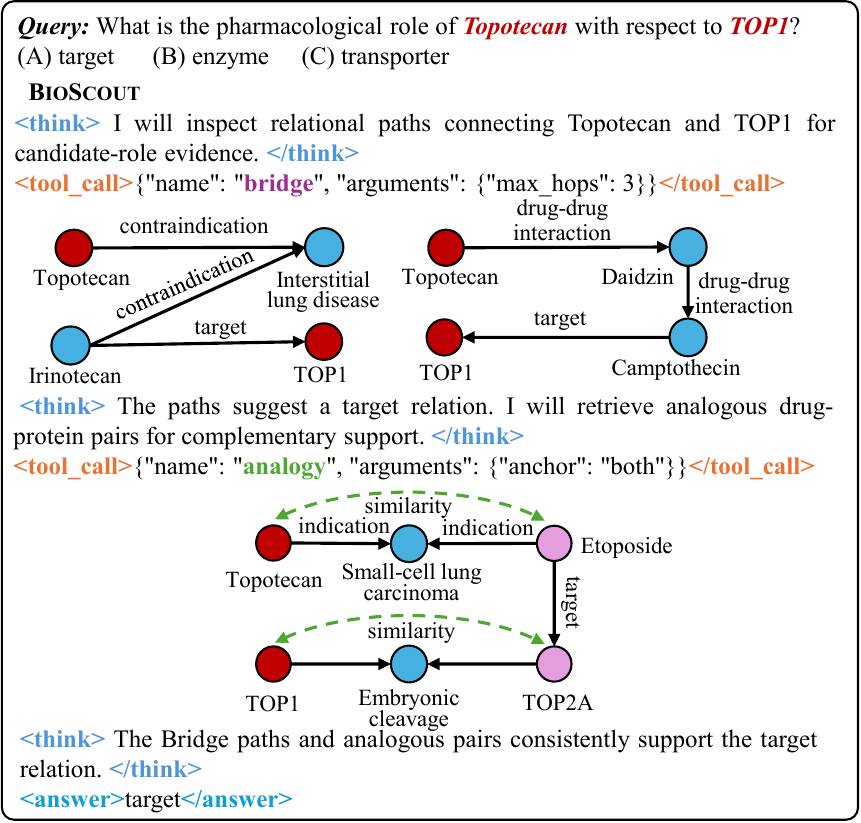}
  \caption{Case study on the Topotecan--TOP1 query. \ours{} combines indirect \textsc{Bridge} paths with a type-consistent \textsc{Analogy} witness and correctly predicts \textit{target}. The trajectory is abbreviated for clarity.}
  \label{fig:case}
\end{figure}
Figure~\ref{fig:ablation}(a) uses online evidence interventions to test whether \ours{} relies on the acquired evidence. Removing evidence while preserving the interaction structure reduces overall ACC/Macro-F1 by 15.76/18.43 points, while shuffling evidence across queries causes larger drops of 21.72/20.12 points, confirming reliance on query-aligned evidence rather than interaction formatting alone. Figure~\ref{fig:case} illustrates this process for the Topotecan--TOP1 query: \textsc{Bridge} retrieves indirect target-related paths through Irinotecan and Camptothecin, after which the policy invokes \textsc{Analogy} for complementary structural correspondences involving Etoposide and TOP2A before predicting \textit{target}. The predicted relation aligns with Topotecan's prescribing information, which describes binding to the topoisomerase I--DNA complex to block single-strand re-ligation \citep{dailymedTopotecan}, and with mechanistic studies of TOP1 inhibition \citep{liu2022top1}, demonstrating evidence-grounded and traceable predictions.

\section{Conclusion}
We introduced \ours{}, an LLM agent for biomedical KG link prediction that acquires query-relevant evidence through multi-turn interaction and constructs inspectable prediction-time subgraphs. The agent is trained through biomedical knowledge adaptation, KG interaction behavior cloning, and agentic policy optimization. Experiments show that our 3B model outperforms all baselines across three public benchmarks, while a single checkpoint consistently outperforms same-scale LLM baselines across three PrimeKG tasks. Ablations and evidence interventions confirm the effectiveness of the training pipeline and the predictive relevance of the acquired evidence.

\section{Limitations}
While evidence interventions confirm predictive reliance on query-relevant graph evidence and the agent's trajectories make evidence acquisition traceable, biological mechanism verification and clinical deployment still require domain expert validation. Improving recall on severely imbalanced minority classes (e.g., Major and Minor interactions in DDInter) and further reducing multi-turn inference latency remain directions for future work.

\section*{Acknowledgments}
This work was supported by the National Natural Science Foundation of China [62502553], the Guangdong Province Key Laboratory of Computational Science at the Sun Yat-sen University [2026B1212170047], the Guangdong Basic and Applied Basic Research Foundation [2026A1515012792, 2025A1515060011], and the Lingang Laboratory Fund [LGL8888].

\bibliography{BioScout_Arxiv_v1}

\end{document}